\documentclass[conference]{IEEEtran}
\IEEEoverridecommandlockouts
\usepackage{cite}
\usepackage{amsmath,amssymb,amsfonts}
\usepackage{algorithm,algorithmic}
\usepackage{graphicx}
\usepackage{textcomp}
\usepackage{tikz}
\usepackage{booktabs}
\usepackage{multirow}
\usetikzlibrary{shapes.geometric, arrows}
\tikzstyle{startstop} = [rectangle, rounded corners, minimum width=in, minimum height=1cm,text centered, draw=black, fill=red!20, rounded corners]
\tikzstyle{io} = [trapezium, trapezium left angle=70, trapezium right angle=110, minimum width=1in, minimum height=1cm, text centered, draw=black, fill=blue!20]
\tikzstyle{process} = [rectangle, minimum width=1in, minimum height=0.25in, text centered, draw=black, fill=white!20, rounded corners]
\tikzstyle{decision} = [diamond, minimum width=1in, minimum height=0.3in, text centered, draw=black, fill=green!20, rounded corners]
\tikzstyle{arrow} = [thick,->,>=stealth]

\def\BibTeX{{\rm B\kern-.05em{\sc i\kern-.025em b}\kern-.08em
    T\kern-.1667em\lower.7ex\hbox{E}\kern-.125emX}}
\begin{document}
\title{Classifying 
Protein Crystallization Trial Images Using Subordinate Color Channel 
}

\author{\IEEEauthorblockN{Truong X. Tran, Ramazan S. Aygun}
\IEEEauthorblockA{\textit{DataMedia Lab, Computer Science Department} \\
\textit{University of Alabama in Huntsville}\\
Alabama, USA \\
\{txt0002, aygunr\}@uah.edu}
\vspace{-4ex}
\and
\IEEEauthorblockN{Marc L. Pusey}
\IEEEauthorblockA{\textit{iXpressGenes, Inc.,} \\
\textit{601 Genome Way}\\
Huntsville, AL, USA \\
marc.pusey@ixpressgenes.com}
\vspace{-4ex}
}

\maketitle

\begin{abstract}
This paper presents a new method of segmenting and classifying protein crystallization trial images that were collected using trace fluorescent labeling. Trace fluorescent labeling typically involves fluorescence dye that can re-emit the illumination light at other wavelengths around the principal wavelength. The captured image has a primary color channel with respect to illumination light and fluorescence dye. Crystals will have higher intensity than non-crystal areas. But there might be bright regions that may not be crystals, thereby making inaccurate and not robust trial images classification. In this paper, we utilize the subordinate color channel besides the primary color in the image of trace fluorescently labeled protein solution. This new method extracts  proper features and successfully builds a high accuracy classifier with a low rate of misclassification of crystals as non-crystals. We also present a  framework that could optimize both image segmentation and classification. In our experiments, we achieved around 94\% accuracy with 0.6\% misclassification of crystals as non-crystal.

\end{abstract}

\begin{IEEEkeywords}
Fluorescent Image Analysis, Protein Crystallization, Image Segmentation,  Classification, Robustness. 
\vspace{-1ex}
\end{IEEEkeywords}

\section{Introduction}

Automating analysis of protein crystallization trial images is a critical process. The basic analysis should reveal the presence of a crystal in case crystallization occurs. Despite obtaining high accuracy of around 90\% for classifying crystallization images from various analysis methods, the results are not robust since crystal images can still be classified as non-crystals wasting the effort of setting up trials. More importantly, in this lack confidence system, the crystalline conditions can be misinterpreted as unsuccessful and dropped our of any further consideration. It is important to build classification models which experts can rely on. Once protein crystallization experiments are set up in a wet lab, the automated analysis systems should provide reliable results. 

High-throughput systems could handle both setting up experiments and evaluating outcomes to aid crystallographers in conducting a large number of experiments. Image acquisition, analysis, and classification are major components of evaluating many thousands of the trial images on a daily basis. 
It is important to identify trials containing crystals automatically.  Trace fluorescent labeling (TFL) utilizes fluorescence dye to identify crystals that would have high intensity when exposed to light at the corresponding wavelength. This technique allows to acquire a clear vision of crystal, and successfully to build a standalone automatic imaging and classifying sample screening plates system
\cite{ForsythePusey2006:TFL,Pusey2015:TFL,Sigdel2013:Real-Time,Sigdel2015:CrystPro}.

Segmenting and classifying protein crystallization trial images is a challenging problem due to the diverse content of crystallization trial images. Protein crystallization has many stages such as clear drop, precipitate, needle crystal, large 3D crystal, etc. At any phase, it is possible to have various forms of structures in a droplet of a well plate.
The previous work on TFL system has only focused on the primary wavelength or color channel of the fluorescence dye when analyzing trial images \cite{ForsythePusey2006:TFL,Pusey2015:TFL,Sigdel2013:Real-Time,Sigdel2015:CrystPro,Sigdel2016:FocusAll,Dinc2017:Super-Thresholding,Sigdel2017:Featureanalysis}. Since some images could still be noisy, the noise in images may lead to missing crystals during analysis. Missing crystals during classification has a high cost  \cite{ForsythePusey2006:TFL}. 


Our goal in this paper is to use additional color beyond the primary wavelength of the fluorescence dye to determine the presence of crystals in an image.
Firstly, we introduce a new thresholding method by generalizing green percentile intensity thresholding. Then, we propose a framework that determines the best combination of thresholding method with optimized thresholding parameters along with a classifier to increase the robustness of classification while reducing the possibility of missing crystals. 
Our novel method in this paper utilizes the subordinate color channel to segment and extract valuable features from crystallization trial images. 
For a dataset of 2,756 trial images with 481 containing crystals, we have achieved  94\% accuracy with 0.6\% misclassification of crystals as non-crystals. The rate of misclassifying crystal or likely-lead conditions as non-crystals is just around 0.5\%.

The rest of the paper is organized as follows. We provide the related work in Section \ref{Related}. In Section \ref{Background}, we present the background of our method and explain TFL. Our method is explained in Section \ref{Proposed}. Experimental results are presented in Section \ref{Expt}.  Finally, the last section concludes our paper. 

\vspace{-1ex}
\section{Related Work}\label{Related}

\begin{figure}
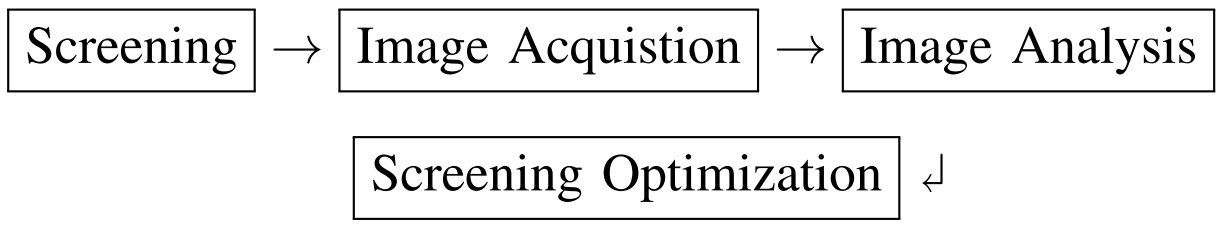

$\fbox{Screening}\rightarrow \fbox{Image Acquistion}\rightarrow \fbox{Image  Analysis} $ \\
\newline
\noindent\hspace*{0.9in}\fbox{Screening Optimization} \rotatebox[origin=c]{180}{$\Rsh$} 
\caption{Pipeline of analysis of crystallization trial images}
\vspace{-15pt}
\label{fig:pipeline}
\end{figure}

The pipeline of analyzing crystallization trial images could be briefly summarized as in Figure \ref{fig:pipeline}. The screening process includes preparation of the sample protein solution and setting-up plates. To examine and evaluate a sample solution, the plates are scanned. The acquired images are analyzed and classified into categories or assigned a numerical score indicating the phase of the crystallization process. The analysis results are used for future optimization of the screening solution.

Having an accurate protein crystallization analysis with very low possibility of missing crystals is essential for robustness of automated systems. 
The researchers have studied many segmentation and classification methods for different trial images categories.
Spraggon et al. (2002) selected image features through edge detection and texture analysis for classification of crystal experiments (from clear drop to mountable crystal category)\cite{Spraggon2002:Computational}. Then they applied a self-organizing neural network and got an accuracy from 47\% to 82\% for different categories. Zhu et al. (2004) had also extracted geometric and texture features. For the binary classification experiment, they compared support vector machine with automatic decision tree classifier and received the best false positive rate of 14.6\% and the best false negative rate of 9.6\% \cite{Zhu2004:Classification}.
%
%

Bern et al. (2004) extracted gradient and geometry related features from the in-focus region in a drop \cite{Bern2004:AutomaticClassification}. They used a decision tree classifier on five categories of images: ‘empty’, ‘clear’, ‘precipitate’, ‘microcrystal hit’ and ‘crystal’. Their classifier achieved about 12\% false negatives around 14\% false positives.
Pan et al. (2006) used numerical features based on texture and Gabor wavelet decomposition \cite{Pan2006:AutomatedclassificationusingSVM}. Their categories of test images included clear, precipitate, and crystal. They employed support vector machine classification and got less than 4\% false negative rate and 40\% false positive rate. 

Po et al. (2008) extracted features based on detection of interest region, multi-scale Laplacian pyramid filters, and histogram analysis \cite{PO2008:Leveraginggenetic}. For classification, they had combined genetic algorithms and neural networks. Their experimental results got about 88\% true positive, and 99\% true negative rates.
Cumbaa et al. (2010) generated a combination of features including basic statistics, energy, Euler number, Radon-Laplacian features, Sobel-edge features, microcrystal features, and GLCM features \cite{Cumbaa2010:ProteinCrystallizationGrid}. They used random forest classifier which successfully classified 80\% of crystal-bearing images, 89\% of precipitate images, and 98\% of clear drops.

In our previous work, Sigdel et al. (2013) had extracted intensity features and region features from trial images \cite{Sigdel2013:Real-Time}. We classified images into three categories (non-crystal, likely lead and crystal) using multiple perceptron neural network (MLP) and max-class ensemble method. We had obtained 1.2\% misclassifying crystal as non-crystal rate and 88\% overall accuracy. In another study, Dinc et al. (2016) had classified four crystal image categories (needles, small crystals, large crystals, and other crystals) using decision tree and random forest algorithms on region features, edge, corner, and line features. The sensitivity for large crystal category was 88\% \cite{Sigdel2015:Chapter27AutomaticClassification}.  Sigdel et al. (2017) had analyzed different combinations of feature sets, feature reduction, and classification techniques to improve the accuracy of the classifiers. The best classification accuracy of 96\% had been achieved with  0.87 sensitivity for the first level of categorization into non-crystals, likely leads and crystals using intensity features, histogram features, and region features \cite{Sigdel2017:Featureanalysis}.

In the literature, these results among different studies  seem to be inconsistent whether they used similar methods or not. Moreover, the robustness of classification models for protein crystallization trial images has not been achieved yet. In general, misclassification rate of crystals is around 10\% with accuracy around 90\%. This requires the development of reliable and robust protein crystallization analysis systems.


\section{Background}\label{Background}
In this section, we provide a brief overview of the TFL approach, the image segmentation method used in our previous research, and the image dataset used in this study.    
\subsection{Trace Fluorescent Labeling} 
\begin{figure}
\begin {center}
\begin{tikzpicture}[node distance=0.4in]
\node (pro1) [process] {Trace Fluorescent Labeling};
\node (pro2) [process, below of=pro1] {Crystallization Screening};
\node (pro3) [process, below of=pro2] {Fluorescent imaging};
\node (pro4) [process, below of=pro3] {Image analysis};
\node (pro5) [process, below of=pro4] {Optimization trials};
\draw [arrow] (pro1) --(pro2);
\draw [arrow] (pro2) --(pro3);
\draw [arrow] (pro3) --(pro4);
\draw [arrow] (pro4) --(pro5);
\end{tikzpicture}
\end{center}
\vspace{-10pt}
\caption{Stages of protein crystallization analysis using TFL}
\vspace{-15pt}
\label{fig:TFLanalysis}
\end{figure}
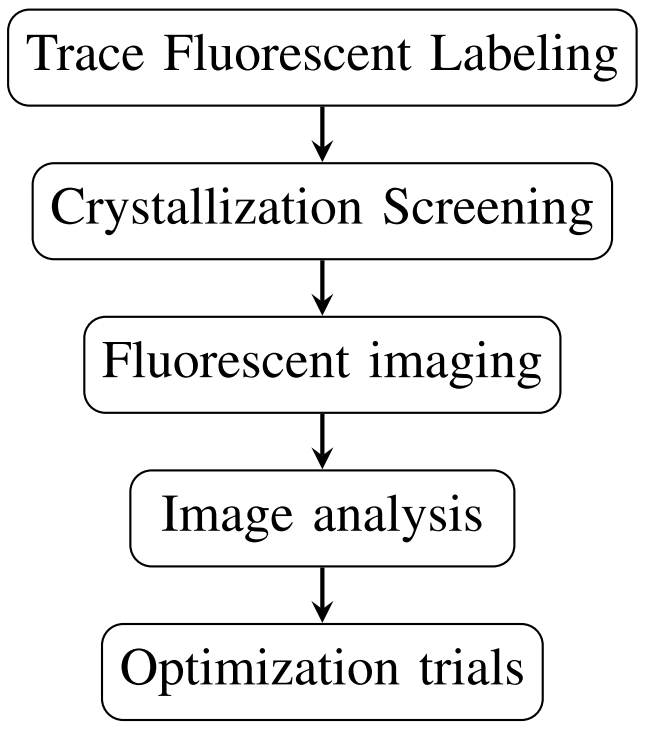

Trace Fluorescent Labeling is an approach of protein crystallization process that allows an experimenter to rapidly determine whether crystals are present in a trial solution\cite{ForsythePusey2006:TFL,Pusey2015:TFL}. The stages of analysis using TFL method is provided in Figure \ref{fig:TFLanalysis}.

In wet lab for our experiments, we use two fluorescence dyes -- carboxyrhodamine 6G (CR; catalog No. C6157) and Texas Red TR (catalog No. T6134). During crystallization screening phase, the sample solution is prepared. Then the plates are sealed, incubated, and scanned in a periodic basis.

For imaging, the well-plate is positioned in the dark chamber of a fluorescence microscope and automatically scanned. The basic components of the microscope include illumination component, optical components, automated control mechanism and computer software. For illumination, the microscope uses 530nm light-emitting diode (LED). The optical components include low pass excitation filter (Omega XF1080), dichroic mirror (Omega XF2012), high pass emission filter (Omega XF3021), and an imaging camera. The control mechanism automatically locates the well location in the plate using the plate configuration\cite{Pusey2015:TFL}.  

During fluorescent imaging phase, the light emitted from LED goes through the low pass filter, objectively reflected by the dichroic mirror to focus on the well solution in the plate. The emitted fluorescence from the solution is collected by the same dichroic mirror and then passed through the high pass filter to the imaging camera. The computer software automatically controls the camera to record the trial images of each well. The trial images are stored in the database together with other experiment data \cite{Pusey2015:TFL,Sigdel2013:Real-Time}. 

 In the image analysis phase, the software analyzes, classifies, and scores each trial image.  A score is assigned  to evaluate the outcome (crystallization phase) of the experiment.  The expert may further analyze images and correct the score if needed. 
 Finally, the optimization trial phase  will carry out the future experiments to optimize the lead conditions. 
 
 
\subsection{Green Percentile Intensity Thresholding}
When TFL is used for protein crystallization experiments, crystals regions have higher intensity than  the background or other areas in the image. So, the intensity-based analysis could be performed for TFL images. Since our TFL imaging uses green light (530nm LED) as the excitation source,  the dominant color channel of acquired images is the green color channel. Therefore, in our previous work, we deployed green percentile intensity thresholding method to binarize and segment the trial images. G90, G97, G99, and G100 were four thresholding methods that generated proper result for our trial images \cite{Sigdel2013:Real-Time,Dinc2017:Super-Thresholding,Sigdel2017:Featureanalysis}. 
Our method also used a minimum threshold on gray level (t\textsubscript{min}) expecting that pixels of interest should have satisfactory intensity values if crystallization occurs. 
For example, in case of G90 thresholding, a threshold value T\textsubscript{G90} is computed as the 90\textsuperscript{th} percentile intensity of the green component in all pixels. It means that 90\% of the pixels in the image have green component intensity smaller than threshold T\textsubscript{G90}. For binarization, a pixel is considered as foreground if its overall gray intensity is greater than t\textsubscript{min} and green intensity greater than T\textsubscript{G90}. On the other hand, the maximum green intensity thresholding, G100, uses T\textsubscript{G100} - the maximum green intensity among all pixels in the image.  In this case, the foreground constitutes all pixels with the green component intensity equal to T\textsubscript{G100} and gray level larger than t\textsubscript{min}. 

\subsection{Dataset}
\begin{figure}[t]
\centerline{\includegraphics[width=0.5\textwidth]{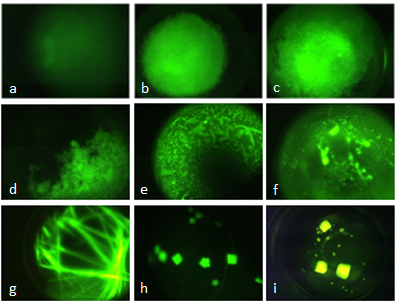}}
\vspace{-10pt}
\caption{(a-c) non-crystal, (d-f) likely lead, (g-i) crystal samples}
\vspace{-15pt}
\label{fig:sample}
\end{figure}

Our dataset consists of 2756 images which were manually classified based on Hampton scoring by an expert \cite{Sigdel2017:Featureanalysis}. In this paper, the images are categorized into  non-crystal (1600 images), likely lead (675 images) and crystal (481 images) groups. Because most of the protein crystallization trial results belong to the non-crystal category, we added more crystal images into the dataset to reduce this imbalance. The likely-lead category includes trial images that may need an additional expert scan to detect any misclassified potential crystal. Adding an intermediate category between crystals and non-crystals as likely-leads saves  significant effort during the manual scanning process \cite{Sigdel2013:Real-Time}.  Fig.~\ref{fig:sample} shows sample images of the three categories.

\section{PROPOSED METHOD: USING SUBORDINATE COLOR CHANNEL}\label{Proposed}
\subsection{Motivation}

In TFL protein crystallization, although crystals generally have the highest intensity in an image, sometimes there might be bright spots which may not be crystals \cite{Pusey2015:TFL}. Moreover, in some images, crystals appear within large (green) lower intensity area. In some images, crystals might be out of focus and blurry. Segmentation and classification of those images are challenging.

We have used SpectraViewer tool \cite{ThermoFisherScientificInc.FluorescenceSpectraViewer} to simulate the fluorescence emission spectrum of the crystallization trials.   
Fig.~\ref{fig:spectra} shows the spectrum  of both excitation and emission light for two florescence dyes when illuminated by 530nm LED. 
For example, for Rhodamine 6G, the wavelength around 550nm is dominant. However, it also emits light for wavelengths greater than 600nm despite having lower intensity in images. If the far right side of Fig. \ref{fig:spectra} for wavelength from 600-700nm is considered as a long tail, this side has intensity values in the red channel of RGB images. However, we do not expect any considerable intensity for the blue channel.
 The high pass emission filter of the microscope system will pass wavelength in the long tail to the imaging camera. We consider the emitted light in the long tail (red channel in our case) as the subordinate channel. 

\subsection{Preliminary Analysis}

After this analysis, rather than using the primary color channel, we have considered using other color channels based on the filter used on the microscope. We had two observations for the secondary or subordinate color channel: 1) The fluorescence dye  may emit light at different wavelengths,  and 2) the analysis of other color channels may provide better results than the analysis of the primary  color channel.

\begin{figure}[t]
\centering
\minipage{0.4\textwidth}
\includegraphics[width=\linewidth]{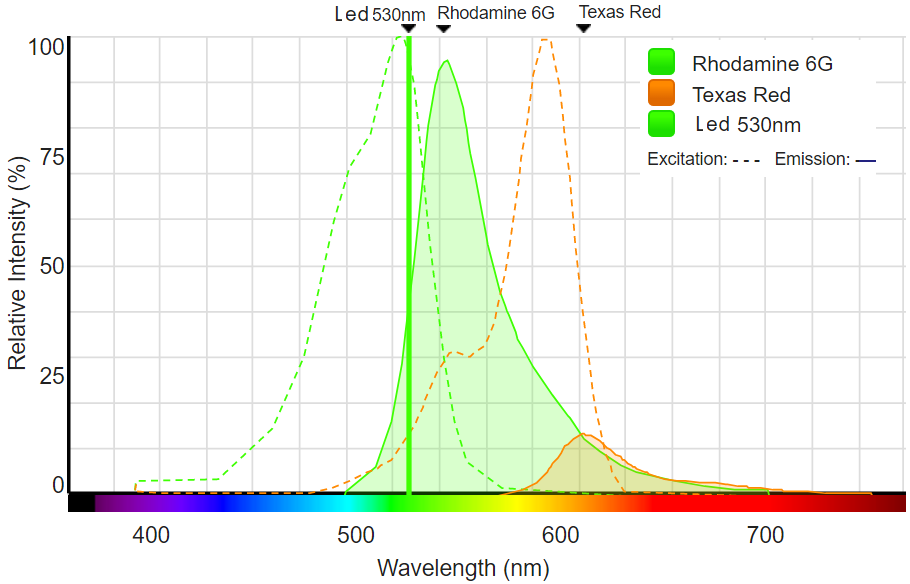}
\vspace{-22pt}
\caption{Fluorescence spectra when illuminating Carboxyrhodamine 6G and Texas Red with 530nm LED}
\vspace{+5pt}
\label{fig:spectra}
\endminipage\hfill
\minipage{0.4\textwidth}
\includegraphics[width=\linewidth]{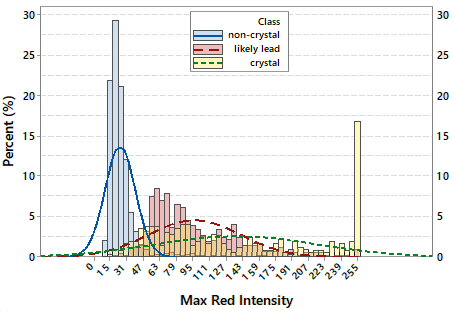}
\vspace{-22pt}
\caption{Histogram of maximum red intensity for all three image categories}
\vspace{+5pt}
\label{fighistred}
\endminipage\hfill
\minipage{0.4\textwidth}
\includegraphics[width=\linewidth]{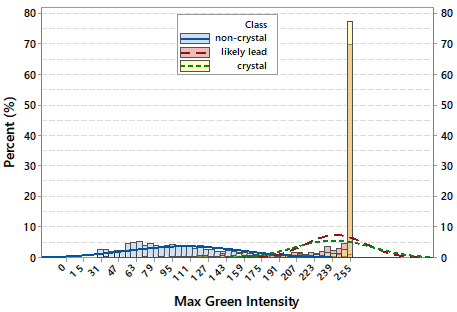}
\vspace{-22pt}
\caption{Histogram of maximum green intensity for all three image categories}
\vspace{-20pt}
\label{fighistgreen}
\endminipage\hfill
\end{figure}

Fig.~\ref{fighistred} displays the histogram of the maximum red intensity of images in our dataset and Fig.~\ref{fighistgreen} displays the histogram for the maximum green intensity.  The histograms have been normalized to reflect the distribution of maximum pixel intensity in each color channel regarding to the categories of the image.  In the red channel, almost all non-crystal images have lower maximum intensity than crystals or likely-leads. For the green channel, the highest intensity value of non-crystal images spread all over the intensity scale. This indicates overlap for the green channel between non-crystal and other categories. These figures show that red channel could be more suitable for classifying images than the green channel. 

\subsection{Method}
Based on these observations about the subordinate channel, we  develop a new method for segmenting and classifying protein crystallization trial images using the subordinate color (red channel in this case). Our method is composed of three main stages: image segmentation, feature extraction, and classification model selection process. 


\paragraph { Subordinate Color Percentile Intensity Thresholding Algorithm - SPI}


In this study, for image segmentation, we introduce SPI thresholding algorithm. SPI could convert the original image to binary image based on the intensity of subordinate color (the red color in this case). In general, SPI could binarize image in any color channel. 

SPI has three critical threshold values. The main one is the \textit{percentile threshold} value that satisfies the percentile intensity threshold. For example, if the percentile is chosen as 90\% for a channel, the percentile threshold is selected in a way that 90\% of intensity values are below this threshold. The second threshold value is about minimum intensity requirement. Especially, for crystal images, there must be some high intensity regions. Crystal regions should have enough intensity. For this purpose,  t\textsubscript{min} is defined to disregard pixels having intensity values than this threshold. This threshold is based on the color-channel intensity instead of the gray-level intensity. The third threshold is called flexible threshold and denoted as t\textsubscript{max}. Sometimes, the percentile threshold could be a little high and crop parts of crystal regions. To relax this threshold, t\textsubscript{max} is introduced. Even though a pixel's value is less than the percentile threshold, it may be chosen as a foreground pixel if its intensity value is greater than t\textsubscript{max}.


SPI is somewhat general form of green percentile intensity thresholding, since it is applicable to any color channel and it uses one more threshold, t\textsubscript{max}. Moreover, thresholds t\textsubscript{min} and t\textsubscript{max} are applied on the same color channel.

SPI algorithm first extracts the color \texttt{C} channel \texttt{I\textsubscript{C}} of the original image \texttt{I}. Then it calculates a threshold T\textsubscript{CP} as P\textsuperscript{th} percentile intensity of color \texttt{C} component. Finally, the pixel \texttt{i} in \texttt{I\textsubscript{C}} is set as foreground if its color (\texttt{C}) intensity \texttt{I\textsubscript{C}(i)}is greater than both t\textsubscript{min} and T\textsubscript{CP}, or greater than or equal to  t\textsubscript{max}. Otherwise, it is set as a background pixel.



\begin{algorithm}
\caption{SPI}
\begin{algorithmic}[1]\label{spiAlg}
 \renewcommand{\algorithmicrequire}{\textbf{Input:}}
 \renewcommand{\algorithmicensure}{\textbf{Output:}}
  \REQUIRE Original Image: \texttt{I}
  \REQUIRE Color channel: \texttt{C}
  \REQUIRE Percentile threshold level: \texttt{P}
  \REQUIRE Intensity condition of color \texttt{C}: t\texttt{\textsubscript{max}}, t\texttt{\textsubscript{min}}
  \ENSURE  Binary image: \texttt{B}
\STATE Obtain channel \texttt{I\textsubscript{C}} from \texttt{I}  under color \texttt{C} 
\STATE Compute threshold \texttt{T\textsubscript{CP}} that \texttt{P} percent of pixels in \texttt{I\textsubscript{C}} has color \texttt{C} intensity $<$ \texttt{T\textsubscript{CP}}

\STATE FOREACH pixel \texttt{i} in \texttt{I\textsubscript{C}} with intensity  \texttt{I\textsubscript{C}(i)} 
\STATE IF (\texttt{I\textsubscript{C}(i)}$>$t\texttt{\textsubscript{min}} $\&$ \texttt{I\textsubscript{C}(i)}$>$\texttt{T\textsubscript{CP}}) $\|$ (\texttt{I\textsubscript{C}(i)} $>=$ t\texttt{\textsubscript{max}}) ~~~~~~~~~THEN
\STATE  ~~~~~~Set pixel \texttt{i} as foreground
\STATE ELSE set pixel \texttt{i} as background 
\end{algorithmic}
\end{algorithm}


We are going to use the following notation to denote SPI thresholding on a color channel \texttt{C} at a particular percentile intensity \texttt{P}: S followed by the color channel and the color channel followed by the percentile as SCP where S indicates it is SPI thresholding method. For example, SR90 means SPI thresholding (S) on red channel (R) with $90^{th}$ percentile. In addition, 
SR90 uses (t\textsubscript{max}) and (t\textsubscript{min}) thresholding values.


In the original green percentile intensity thresholding method described in  Section \ref{Background}.B, t\textsubscript{min} is based on the gray level. When we adapt  t\textsubscript{max} threshold to the original green percentile intensity method, this flexible threshold is applied for gray level as well. 
For example, consider a pixel \texttt{i} in green channel \texttt{I\textsubscript{G}} with intensity \texttt{I\textsubscript{G}(i)} and general gray level \texttt{I\textsubscript{gray}(i)}. This pixel is set as a foreground pixel for green percentile intensity thresholding using three threshold values, (t\textsubscript{max}), (t\textsubscript{min}), and T\textsubscript{GP} if the following condition is satisfied. 

\fbox{(\texttt{I\textsubscript{gray}(i)}$>$t\texttt{\textsubscript{min}} $\&$ \texttt{I\textsubscript{G}(i)}$>$\texttt{T\textsubscript{GP}}) $\|$ (\texttt{I\textsubscript{gray}(i)} $>=$ t\texttt{\textsubscript{max}})}

\vspace{6pt}
\paragraph{Region Features Extraction} Based on the original trial image and binary image, we extract general binary image features and connected region features\cite{Sigdel2013:Real-Time}. The general binary image features include 7 attributes: the ratio of foreground to image size, the ratio of convex hull area to image size, average foreground intensity, the standard deviation of foreground intensity, the average intensity of the background intensity, the standard deviation of background intensity, and the number of connected regions. The connected regions are identified using connected component labeling. For each connected region, 9 features have been extracted including the average intensity of region, standard deviation of intensity, the area of region, filled area, perimeter, equivalent circular diameter, convex hull area, eccentricity, and region’s extent \cite{Sigdel2013:Real-Time,Sigdel2017:Featureanalysis}.  From each image, only 5 largest connected regions are analyzed leading to 5*9 = 45 attributes. If an image has less than 5 connected regions, the attribute values are set to 0 accordingly. In summary, for each trial image, 52 (7 + 5*9) features have been extracted.

\begin{figure}[bp]
\vspace{-20pt}
\centerline{\includegraphics[width=0.5\textwidth]{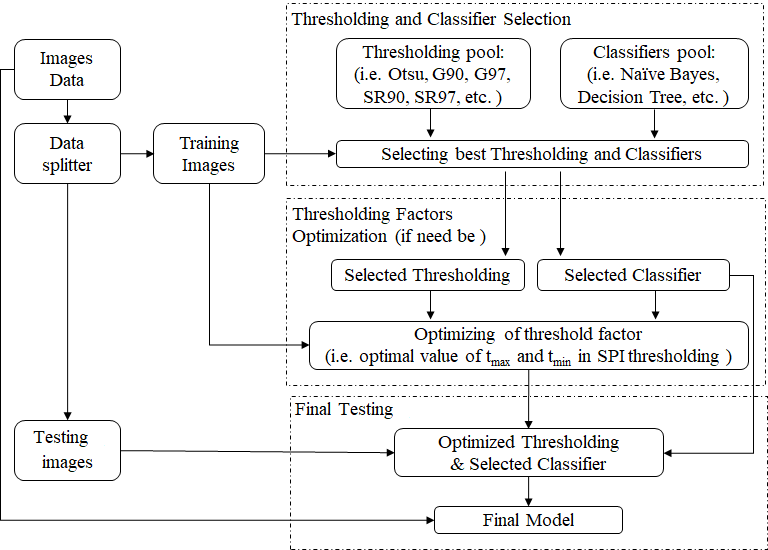}}
\vspace{-10pt}
\caption{Segmentation and Classification Optimization Framework (SCOF)}
\vspace{-14pt}
\label{figframework}
\end{figure}

\paragraph{Segmentation and Classification Optimization Framework (SCOF)}

A major challenge of image segmentation by thresholding methods is the choice of proper threshold. SPI thresholding and green percentile thresholding now use three threshold values: percentile threshold, t\textsubscript{min}, and t\textsubscript{max}. Finding proper threshold values is always challenging and sometimes experts choose an empirical threshold value by analyzing image contents, which make the thresholding algorithm vulnerable to incorrect binarization. In this paper, we also develop a framework for choosing threshold values and classifiers. We name this framework as segmentation and classification optimization framework. The algorithm takes input a set of thresholding methods. If the thresholding methods are percentile based, then thresholding methods are labeled with their percentiles such as G90, SR97, etc. In addition, the algorithm utilizes a set of classifiers. Images are thresholded based on each thresholding method and region features are extracted using original and binarized images. These features are fed to each classifier for building a model to categorize images. The pair of thresholding method and classifier that achieves the best performance is selected for the next stage.

The next stage iteratively evaluates different combinations of t\textsubscript{min} and t\textsubscript{max} using this selected thresholding method and classifier from the previous stage. The threshold values that achieve the best performance are selected for the algorithm. Optimizing these threshold values are needed if the thresholding method uses them, otherwise this stage could be skipped. For instance, Otsu's thresholding method calculates its own optimum threshold value based on the assumption of bimodal histogram distribution\cite{Otsu1979AHistogram}. After all threshold values, thresholding method, and the corresponding best classifier are determined, the final learning model is generated and then evaluated.


The stages of this SCOF framework is provided in Fig.~\ref{figframework}. The SCOF framework has roughly three stages: i) thresholding and classifier selection, ii) optimizing the thresholding method by determining the best parameters for the thresholding method, and iii) final evaluation of the optimized thresholding method with the best classifier.
Its steps can be briefly summarized as follows:

\begin{itemize}
\item First, the data splitter randomly divides image dataset into training and testing sets using stratified sampling. 

\item In the thresholding and classifier selection phase, the training images are segmented using a number of thresholding methods such as Otsu, G90, G97, SR90, SR97, etc. Then, the extracted feature sets using original and binarized images are used to train a number of classifiers.  The performance of classification models helps choose the best thresholding and the best classifier algorithm.   

\item In the thresholding factors optimization phase, if needed, the selected thresholding from the previous phase is optimized  by testing different values of its  parameters such as t\textsubscript{max} and t\textsubscript{min}. 
In each iteration of optimization, the training images are segmented by applying different combinations of these threshold values. The region features are extracted in each iteration and used to train a model with the selected classifier algorithm. At the end of this phase, all trained models are evaluated. The parameters (or threshold values) which give the best performance is selected with the thresholding method along with the best classifier (which was selected in the previous stage) for the final testing phase.

\item The final testing phase uses the test set to evaluate the optimized thresholding method and the selected classifier algorithm independently. 
\end{itemize}

\section{Experiments and Results}\label{Expt}
In this study, we used MATLAB 2016a for image segmentation. The classification models in Weka data mining tool and library were used. All programs were run on Windows 10 Intel(R) Core(TM) i7-6700K CPU @4.00GHz system with 64GB memory. It took about 0.06 seconds to process and extract features for an image using a single thresholding algorithm.

We used 90\% of the image dataset for the first two stages of SCOF. The remaining 10\% of the data was used in the final testing (evaluation) of the optimized model. The images were randomly split but preserved the ratio among image categories as in stratified sampling. 


\subsection{Evaluation Measures}
We use the following criteria to evaluate the performance of the classification model.  

\begin{enumerate}
\item Misclassification of both likely-leads and crystals as non-crystal rate (lower is better):
\begin{equation}
MLC = \frac{ml + mc}{l + c}\label{eq1}
\end{equation}

\item Misclassification of crystals as non-crystal rate (lower is better):
\begin{equation}
MC = \frac{ mc}{c}\label{eq2}
\end{equation}

\item Accuracy (higher is better)
\begin{equation}
ACC = \frac{ cn + cl  + cc}{n +l+c}\label{eq3}
\end{equation}
\end{enumerate}

\noindent
where 

$n$ is the number of non-crystals,

$l$ is the number of likely-leads,

$c$ is the number of crystals,

$cn$ is the number of correctly classified  non-crystals,

$cl$ is the number of correctly classified likely leads,

$cc$ is the number of correctly classified crystals,

$ml$ is the number of likely-leads  misclassified as non-crystal, and

$mc$ is the number of crystals misclassified as non-crystal.

In this study, the objective is to reduce the cost of  missing any promising lead condition as much as possible. Therefore, when evaluating classification model, MLC rate has the highest priority followed by MC and then ACC.

\subsection{SCOF: Thresholding and classifier selection}
This first stage of SCOF is related to thresholding and classifier selection phase of SCOF framework.

\paragraph {Procedure}

We compared three thresholding methods: Otsu thresholding, green percentile intensity thresholding, and SPI thresholding in red color channel.
For green percentile green intensity thresholding method, we used four percentiles for thresholding as G90, G97, G99, and G100. 
The t\textsubscript{min} was set equal to 40 as reported in our previous research \cite{Sigdel2013:Real-Time,Dinc2017:Super-Thresholding,Sigdel2017:Featureanalysis} and t\textsubscript{max} was set to 255 (the highest value on gray scale). 


For SPI thresholding in red color channel, four percentiles for thresholding as SR90, SR97, SR99 and SR100 were used. Since initially their performances are not known yet, we set t\textsubscript{min} = 0, the lowest red intensity value, and set t\textsubscript{max} equal to 255. 
Otsu's thresholding does not require t\textsubscript{min} or t\textsubscript{max} factor.  
As a result, 9 thresholding methods were provided to the thresholding pool of SCOF framework.   

For classification, we used four classifiers: Naive Bayes (NB), Decision Tree (DT), Random Forest (RF), and Multilayer Perceptron neural network (MLP). As a DT classifier, we used C4.5 algorithm and the pruning condition was set as (minimum) 2 instances per leaf. The random forest classifier used 100 trees. MLP classifier had a single hidden layer with 27 nodes. These classifiers  were evaluated by applying 10-fold cross validation.

\paragraph {Result}

Table \ref{tabclassifier} shows the average MLC and  average ACC rate of each classifier  when features from different thresholding methods are used. In this comparison, RF had the smallest average MLC rate  of 3.73\%, so we selected RF classifier for the next stage. Furthermore, RF also had the highest average ACC of 91.73\%. DT's performance is slightly better than MLP but worse than RF in this experiment.  NB had the lowest ACC (76.92\%) and the highest MLC rate (15.30\%) and was not evaluated for other stages. 

\begin{table}[b]
  \centering
  \caption{Comparison of classifiers performance}
  \vspace{-5pt}
    \begin{tabular}{lrr}
    Classier & Average MLC Rate (\%) & Average ACC Rate (\%) \\
    NB    & 15.30    & 76.92 \\
    DT    & 4.58  & 88.37 \\
    RF    & 3.73  & 91.73 \\
    MLP   & 4.35  & 85.92 \\
 \bottomrule
    \end{tabular}%
    \vspace{-10pt}
  \label{tabclassifier}%
\end{table}%


\begin{table}[b]
  \centering
  \caption{Performance of RF classifier vs different thresholding}
  \vspace{-5pt}
    \begin{tabular}{lrrr}
    Thresholding & MLC(\%) & MC(\%) & ACC(\%) \\
    Otsu  & 8.46  & 15.24 & 89.72 \\
    G90 & 4.62  & 7.85  & 91.21 \\
    G97 & 4.23  & 7.39  & 90.69 \\
    G99 & 3.75  & 6.24  & 90.60 \\
    G100 & 4.23  & 5.54  & 92.14 \\
    SR90 & 0.96  & 1.62  & 93.91 \\
    SR97 & 1.35  & 2.31  & 93.79 \\
    SR99 & 0.96  & 0.92  & 93.39 \\
    SR100 & 5.00  & 5.54  & 90.16 \\
 \bottomrule
    \end{tabular}%
    \vspace{-15pt}
  \label{tabrf}%
\end{table}%

Next, we analyze the average MLC rate using DT, RF, and MLP classifiers for each thresholding method. 
The lowest average MLC value was 2.47\% using SPI thresholding method in red color channel. Otsu's thresholding yielded the largest value of 8.53\% followed by green percentile intensity thresholding (4.90\%). 






Since RF was selected as the best classifier  for our training images, the thresholding selection was based on the performance of RF classifier. Table \ref{tabrf} shows the performance of RF classier for features extracted from different thresholding methods. Otsu's thresholding gave the highest MLC rate of 8.46\% and the lowest ACC of 89.72\%. The best result in this SCOF framework was obtained using  SR99 with the lowest MLC rate of 0.96\% and MC rate of 0.92\%. Hence, the SCOF framework will use SR99 thresholding for the later stages. For comparison purposes, we also evaluate the performance of the best green percentile intensity thresholding method (G99 with MLC rate of 3.75\% and MC rate of 6.24\%) in later phases.


%





\begin{figure}[t]
\centerline{\includegraphics[width=0.4\textwidth]{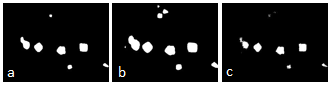}}
\vspace{-10pt}
\caption{Binary image of crystal in Fig.1.h conducted by different thresholding: (a) Otsu; (b) Green channel: G99,  t\textsubscript{max} = 255, t\textsubscript{min} = 40, and   (c) Red channel: SR99  t\textsubscript{max} = 255, t\textsubscript{min} = 0  }
\vspace{-10pt}
\label{fig7}
\end{figure}

Thresholding methods are able to generate proper binarization if images have clearly separated regions as in Fig.~\ref{fig:sample} (h). The binarization results of Otsu, G99 and SR99 thresholding methods are shown in Fig.~\ref{fig7}. Any of the thresholding methods could be chosen for this image.

\begin{figure}[t]
\centerline{\includegraphics[width=0.4\textwidth]{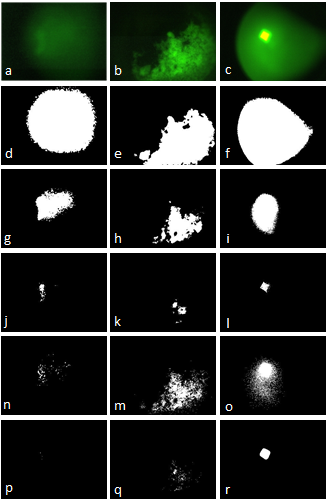}}
\vspace{-10pt}
\caption{Binary images conducted by different thresholding: (a) original non-crystal; (b) original likely lead; (c) original crystal; (d - f) Otsu thresholding; (g-i) G90, and (j-l) G99 where t\textsubscript{max} = 255, t\textsubscript{min} = 40; \newline 
(n-o) SR90, and (p-r) SR99 where t\textsubscript{max} = 255, t\textsubscript{min} = 0. }
\vspace{-10pt}
\label{fig6}
\end{figure}

Crystal or foreground regions are not always easily separable from the background for images as shown in the first row of Fig.~\ref{fig6}. Otsu's thresholding method generates a large foreground area that includes background or non-crystal regions as shown in Fig.~\ref{fig6}(d-f). While G90 makes slight improvement with respect to Otsu's method by cropping some of the background or non-crystal regions as shown in Fig.~\ref{fig6}(g-i), its output images would be deemed incorrect. The other three methods, G99, SR90, and SR99, have produced better results. G99 still generates foreground regions that belong to background (Fig.~\ref{fig6}(j)), however its crystal binarization shown in Fig.~\ref{fig6}(l) would be acceptable. SR90 results are shown in Fig.~\ref{fig6}(n-o). The best results are generated by SR99 as shown in Fig.~\ref{fig6}(p-r) which removed non-crystal areas and background quite well as in Fig.~\ref{fig6}(p) and had a clear crystal region as depicted in Fig.~\ref{fig6}(r).



\subsection{SCOF: Optimizing Thresholding Factors}
The second stage examined the thresholding factor optimization phase of the SCOF framework.

\paragraph{Procedure}
We performed optimization of t\textsubscript{min} and t\textsubscript{max} for  G99 and SR99  methods following the results from  the previous stage. In each iteration, t\textsubscript{max} or t\textsubscript{min} threshold values are updated for  G99 and SR99. The region features of training images were extracted appropriately. Table \ref{tabexp2seting} summarizes the parameter settings for iterations. 

For classification, we used the RF classifier as the best classifier from  the first stage. We trained classification models on different feature sets extracted in each thresholding optimization iteration. The models were evaluated using 10-fold cross-validation. 
\begin{figure}[tp]
\centerline{\includegraphics[width=0.4\textwidth]{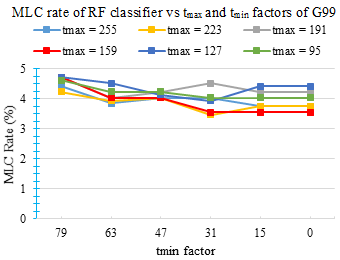}}
\vspace{-12pt}
\caption{MLC rate of RF classifier trained on feature sets extracted by different optimization iteration of G99.}
\vspace{-10pt}
\label{chart2}
\end{figure}

\begin{figure}[tp]
\centerline{\includegraphics[width=0.4\textwidth]{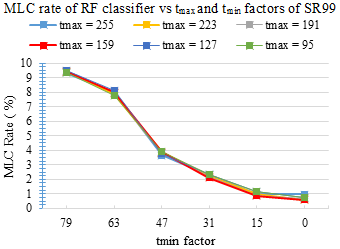}}
\vspace{-10pt}
\caption{MLC rate of random forest classifier trained on feature sets extracted by different optimization iteration of SR99.}
\vspace{-10pt}
\label{chart3}
\end{figure}
\paragraph {Result}
\begin{table*}[t]
  \centering
  \caption{Experiment 2 setting}
    \begin{tabular}{lccccc}
    Method &  \multicolumn{1}{l}{Percentile intensity (\%)} & \multicolumn{1}{l}{Initial t\textsubscript{min}} & \multicolumn{1}{l}{Initial t\textsubscript{max}} & \multicolumn{1}{l}{$\Delta$ t\textsubscript{min}} & \multicolumn{1}{l}{$\Delta$ t\textsubscript{max}} \\
    Green percentile intensity thresholding &  99    & 0     & 255   & 16    & 32 \\
    SPI thresholding in Red color &  99    & 0     & 255   & 16    & 32 \\
\bottomrule
    \end{tabular}%
    \vspace{-20pt}
  \label{tabexp2seting}%
\end{table*}%

Fig.~\ref{chart2} displays the graph of MLC rate of RF classifier with respect to different t\textsubscript{max} and t\textsubscript{min} values in each optimization iteration of G99 thresholding
The lowest MLC rate was about 3.5\% and the maximum MLC rate was about  4.7\%. This plot shows that G99 does not benefit much from the optimization process. 

Fig.~\ref{chart3} provides the plot of MLC rate using RF classifier with respect to different t\textsubscript{max} and t\textsubscript{min} values of SR99 thresholding. This plot shows the efficiency of optimization process for SR99 thresholding. The MLC rate could be reduced from a high rate of above 9\% to a low rate of below 1\%. The lowest MLC rate for RF classifier is just right above 0.5\% when t\textsubscript{max} = 159 and t\textsubscript{min} = 0. We consider these values as optimal settings for the thresholding method.

\subsection{SCOF: Final Testing}
In this stage, we evaluate the performance of SR99 using t\textsubscript{max} = 159, t\textsubscript{min} = 0  and RF classifier. There were two validation processes:
\begin{itemize}
\item Testing 1: Hold-out method by using 90\% images for training and the rest for testing. 
\item Testing 2: 10-fold, 5-fold and 3-fold cross-validation.
\end{itemize}

\begin{figure}[t]
\centerline{\includegraphics[width=0.4\textwidth]{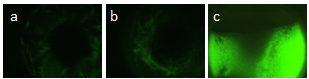}}
\vspace{-10pt}
\caption{Example of misclassified images: (a-b) low intensity needle; (c) birefringent precipitate likely lead }
\vspace{-18pt}
\label{figv}
\end{figure}

The evaluation results are shown in Table \ref{tabvalidation}. For Testing 1, the classification model has MLC rate of 0. This means that our method has not missed any crystal or likely leads image in  test images. For Testing 2, the result of 10-fold and 5-fold cross-validation had the same MLC rate of 0.43\%. For 3-fold cross-validation result, the MLC rate was 0.57\%. All cross validation tests in Testing 2 had the same MC rate of 0.62\%. The overall ACC of all testings was around 94\% as shown in Table \ref{tabvalidation}. This result reflects the stability and robustness of our classification model.  Sample misclassifications of crystals are shown in Fig.~\ref{figv}. 



\begin{table}[t]
  \centering
  \caption{Classification model testing result}
  \vspace{-5pt}
    \begin{tabular}{lcrrr}
          & \multicolumn{1}{c}{Testing 1} & \multicolumn{3}{c}{Testing 2}\\
          & \multicolumn{1}{c}{Use Testing images} & \multicolumn{1}{l}{10-fold} & \multicolumn{1}{l}{5-fold} & \multicolumn{1}{l}{3-fold} \\
    ACC (\%) & 94.56 & 94.30 & 93.65 & 93.75 \\
    MLC (\%) & 0     & 0.43  & 0.43  & 0.57 \\
    MC (\%) & 0     & 0.62  & 0.62  & 0.62 \\
\bottomrule
\vspace{-15pt}
    \end{tabular}%
  \label{tabvalidation}%
\end{table}%

\section{Conclusion}\label{Conclusion}
In this paper, we propose a system of robust segmentation and classification of protein crystallization trial images. It was observed that besides the primary color of fluorescence dye, there is a subordinate color with lower intensity but higher wavelength emitted from trace fluorescently labeled protein solutions when illuminated. In the acquired trial images of our study, the green color is dominant, and red color channel is considered as subordinate color. We present how the subordinate color can provide robust segmentation and classification results. 

The experiments of our subordinate color percentile thresholding (SPI) algorithm and image segmentation and classification optimization framework (SCOF) achieved high accuracy with very low classification error. 
Our model was built using random forest classifier based on image region features obtained from the output of the thresholding method. When subordinate color is used, the intensity values of non-crystal components is distinct from those of crystal regions. This distinction allows our method to robustly isolate crystal from non-crystal images.  
Our classification model obtained 94\% accuracy, about 0.6\% misclassification of crystal as non-crystal, and around 0.5\% misclassification of crystal or leading condition as non-crystal. 

Our method of using other color channel to extract the relevant features rather than the dominant channel, or general gray image when analyze TFL protein crystallization image could be extended to other bioimage analysis application. This research implies that is it important to gather the indicators which correctly identify instances to improve the robustness of an object classification model. In addition, the experiments result showed that our proposed framework of optimizing image segmentation and classification is a promising method to build a realizable classification model. The SCOF framework chooses the best classier from various classification algorithms based on their performance on classifying the image dataset. Furthermore, the framework selects both thresholding method and threshold value based on the available data rather than using one thresholding or a static threshold value.             







\section*{Acknowledgment}
This research was supported by National
Institutes of Health (GM090453) grant and (GM116283) grant.

\bibliographystyle{IEEEtran}
\bibliography{BIBTeX.bib}
\end{document}